%% file: nature_cs_main.tex
\documentclass[12pt]{article}

\usepackage[margin=1in]{geometry}
\usepackage{booktabs}
\usepackage{graphicx}
\usepackage[hidelinks]{hyperref}
\usepackage{microtype}
\usepackage{amsmath}
\usepackage{amssymb}
\usepackage[numbers,sort&compress]{natbib}

\newcommand{\ResultUnavailable}{\texttt{UNAVAILABLE}}

\IfFileExists{numbers.tex}{
  \input{numbers.tex}

}{
  \newcommand{\NumNCases}{\ResultUnavailable{}}
  \newcommand{\NumNMethods}{\ResultUnavailable{}}
  \newcommand{\NumNRepeats}{\ResultUnavailable{}}
  \newcommand{\NumBudgetList}{\ResultUnavailable{}}
  \newcommand{\NumTotalCells}{\ResultUnavailable{}}
  \newcommand{\NumSeedStart}{\ResultUnavailable{}}

  \newcommand{\NumDOneRho}{\ResultUnavailable{}}
  \newcommand{\NumDOneCILo}{\ResultUnavailable{}}
  \newcommand{\NumDOneCIHi}{\ResultUnavailable{}}
  \newcommand{\NumDOneKendallTau}{\ResultUnavailable{}}
  \newcommand{\NumDOneKendallTauCILo}{\ResultUnavailable{}}
  \newcommand{\NumDOneKendallTauCIHi}{\ResultUnavailable{}}

  \newcommand{\NumDTwoFracPassMain}{\ResultUnavailable{}}

  \newcommand{\NumDThreeNSigMethods}{\ResultUnavailable{}}
  \newcommand{\NumDThreeNTested}{\ResultUnavailable{}}
  \newcommand{\NumDThreeNLowN}{\ResultUnavailable{}}
  \newcommand{\NumHolmFWER}{\ResultUnavailable{}}
  \newcommand{\NumHolmFamilySize}{\ResultUnavailable{}}
  \newcommand{\NumHolmThresholds}{\ResultUnavailable{}}
  \newcommand{\NumMCNoiseNTest}{\ResultUnavailable{}}
  \newcommand{\NumMCNoiseMedianRelWidthPct}{\ResultUnavailable{}}
  \newcommand{\NumMCNoiseMaxRelWidthPct}{\ResultUnavailable{}}
  
  \newcommand{\NumMCNoiseNCases}{\ResultUnavailable{}}

}


\title{Benchmarking design-of-experiments guidance in physics-grounded engineering simulations}
\input{authors.tex}
\date{}

\begin{document}
\maketitle
\clearpage
% 行号关闭（投稿版不要行号）
% \linenumbers

\begin{abstract}
\normalsize
Engineering practitioners use design-of-experiments guidance to select
surrogate models, allocate simulation budgets and estimate failure
probabilities. Yet guidance derived from analytical test functions may not
capture the response structures and failure boundaries of engineering
systems. We introduce DOE-Benchmark to examine where this guidance holds
and where case-specific checks are needed. DOE-Benchmark compares
\NumNMethods{} sampling--surrogate combinations across \NumNCases{}
deterministic, low-order simulators in six engineering domains. It assesses
ranking transfer, budget adequacy and failure-probability calibration.
At a budget of ten training samples per input dimension ($10d$), method
rankings agree within the matched analytical--physical panel, with a
Spearman correlation of \NumDOneRho{}. Budget adequacy varies across
response-feature groups: based on point estimates, three of the seven
groups have at least half of the methods meeting the prespecified accuracy
target at this budget. Thus, $10d$ provides a starting point for budget
assessment, with subsequent sample sizes guided by the accuracy achieved
on each case. Failure-probability
estimates show positive average bias, although this pattern is sensitive to
case composition and does not establish a general bias across cases. These
findings distinguish relative method performance from the accuracy needed
for engineering decisions. The case library, reusable implementations and
documented analyses provide a basis for choosing candidate design--model
combinations and checking their accuracy, data requirements and calibration
on the intended application.
\end{abstract}

\section*{Introduction}
Engineering simulation campaigns require decisions about where to collect
data. Design of experiments (DOE) formalises this choice. The sampling design
determines how much information a fixed evaluation budget can provide
for surrogate models, uncertainty quantification and optimisation
pipelines~\cite{montgomery2017,santner2018,forrester2008,queipo2005,forrester2009,gramacy2020,kudela2022soft}.
Because real experiments and high-fidelity simulations are costly, the
methods that guide these decisions are often developed and compared on
closed-form analytical test
functions~\cite{jamil2013,dixon1978}. The Comparing Continuous Optimizers
(COCO) platform standardises these comparisons through its Black-Box
Optimization Benchmarking (BBOB) test set~\cite{hansen2021coco}, and
hyperparameter- and Bayesian-optimisation benchmarks additionally evaluate
machine-learning pipelines on data-driven tasks~\cite{turner2021,eggensperger2021hpobench}.  This literature
produces the practical knowledge on which small-data studies rely: which
sampler and surrogate to choose, how many samples a problem needs, and
whether a surrogate's reliability estimate can be trusted.  Analytical comparisons often use functions chosen for mathematical
convenience, a practice whose blind spots are increasingly under
scrutiny~\cite{kudela2022nmi}.

Analytical test suites do not necessarily reproduce the combination of
features that makes engineering problems hard, including feasibility constraints, failure
boundaries, discontinuities, conservation laws, multiple outputs, physical
scaling and varied response features~\cite{wang2007}. Recent
benchmarks have increased realism in their own settings: PDEBench couples methods to
partial-differential-equation solutions~\cite{takamoto2022pdebench}, and
Olympus emulates noisy chemistry and materials
experiments~\cite{hase2021olympus}. The benchmark of in-the-wild distribution
shifts (WILDS) captures real-world distribution shift for machine
learning~\cite{koh2021wilds}. Most recently, a comparable `reality gap' has been
documented for universal machine-learning force fields, which excel on
computational benchmarks yet miss experimental measurements~\cite{mannan2026uniffbench}.
These resources motivate a complementary question: how well does guidance
from analytical test functions apply to physics-grounded engineering
simulators?

Among these comparators, Olympus is closest in its emphasis on experiment
planning but evaluates noisy emulators, whereas PDEBench is closest in its use
of physics-derived data but targets scientific-machine-learning operators.
More direct domain studies compare Bayesian optimisation across five
experimental materials systems~\cite{liang2021materials} or active-learning
reliability methods on a shared benchmark~\cite{moustapha2022}.  Our benchmark complements these domain-specific studies by combining a
matched analytical--physical ranking comparison with assessments of budget
adequacy and probability calibration across engineering domains.

Building on this context, we examine three decisions in engineering practice:
selecting a method, allocating a simulation budget and assessing a
failure-probability estimate. We first test whether method rankings on
analytical functions persist in a matched panel of physics-grounded cases.
On the physical cases, we then ask whether the common
ten-samples-per-input-dimension ($10d$) rule~\cite{loeppky2009} meets a
specified prediction-accuracy target. We assess this across groups defined by
seven potentially overlapping response-feature labels. We also ask whether
surrogate approximations to explicit failure boundaries introduce systematic
bias in plug-in probability estimates. The probability analysis covers the
failure-probability range represented in the case library and excludes
specialised rare-event algorithms. The hypotheses and decision thresholds for
these three questions were specified in the archived protocol (Methods).

\begin{figure}[htbp]
  \centering
  \includegraphics[width=\linewidth]{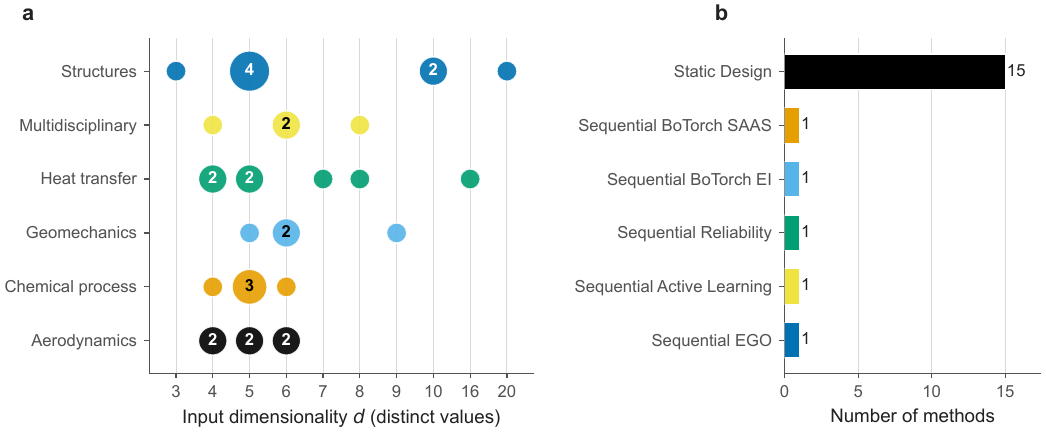}
  \refstepcounter{figure}\par\smallskip
  {\small Figure~\thefigure}
  \label{fig:scope}
\end{figure}

The benchmark examines three distinct aspects of DOE guidance. Method
rankings agree within the matched panel, whereas sample-budget adequacy varies
across response-feature groups and failure-probability bias is sensitive to case composition. This distinction preserves the value of
analytical comparisons while identifying decisions that require physical-case
validation. The benchmark, archived protocol and evidence-graded guidance
are organised for reuse and extension.
Figure~\ref{fig:scope} summarises the scope of the case library and method
pool.

\section*{Results}

\subsection*{A physics-grounded case library spanning six engineering domains}
DOE-Benchmark contains \NumNCases{} deterministic simulation cases spanning
structures ($8$ cases), heat transfer ($7$), aerodynamics ($6$), chemical
engineering ($5$), geomechanics ($4$) and multidisciplinary design ($4$); input
dimensionality ranges from $3$ to $20$ (median $5$) and every case returns three
outputs (Supplementary Table~S15).
The structural cases cover stress, deflection, buckling and vibration; thermal
cases cover conduction, heat dissipation, battery heating and solidification.
Aerodynamic cases range from airfoil and wing models to rotor, intake and
waverider performance. Chemical cases cover reactors, combustion and nozzle
flow, while geomechanics covers seepage, consolidation and contaminant transport.
The multidisciplinary cases connect simplified aircraft, pressure-vessel,
wind-turbine and photovoltaic models to system performance. Scalable beam and
wall variants are separate cases, rather than distinct physical model families.

Sixteen of the \NumNCases{} cases have explicit failure boundaries and enter
the failure-probability analysis. We characterise input contributions using
Sobol' total-effect sensitivity indices, which measure each input's
contribution to output variance, including its interactions with other
inputs~\cite{saltelli2008}. For the output selected in each case's
sensitivity audit, twenty-three cases have a sum of total-effect indices
greater than $1.05$ and are classified as interaction-dominated. This
criterion is distinct from the strong-interaction response-feature label used in the
budget analysis. The Sobol' sensitivity summaries accompany the case-level
domain, dimension and failure-boundary metadata (Supplementary
Tables~S2 and~S3). Response-feature labels are recorded in the case registry
and accompanying datasheet.

These closed-form and low-order numerical models have documented physical
assumptions. The available supporting evidence varies by case, from analytic
controls and external validation notes to plausibility checks alone
(Supplementary Table~S3). Plausibility-only cases provide stress tests within
this low-fidelity model library. The construction criteria and the scope of
the checks are described in Methods.

A single example illustrates what the physics-grounded cases add. In the
twenty-input variable-section beam case,
the twenty segment heights of a cantilever jointly determine its first two
natural vibration frequencies and its total mass.  The mass is a simple sum of
the segment heights, but the frequencies come from a stiffness--mass eigenvalue
problem. Each height enters the stiffness as its cube, and segments near the
clamped root matter more than those near the free tip. The three outputs
therefore range from linear to nonlinear and sparse within one physical system.
Classical closed-form functions such as Branin or Hartmann do not represent
this mixed, multi-output behaviour. This within-case heterogeneity motivates the response-feature
and per-output analyses reported below and in Supplementary Table~S12.

This combination distinguishes DOE-Benchmark from prior evaluation resources.
Analytical libraries and the more realistic recent benchmarks each provide some
of the necessary ingredients; this benchmark pairs deterministic physical
ground truth, explicit failure boundaries, multi-output engineering cases and a
prespecified, fully scripted protocol with a direct test of
analytical-to-physical transfer. A
qualitative comparison with adjacent benchmarks is given in the Supplementary
Information.

The following prespecified analyses address rank transfer (D1), budget
adequacy (D2) and failure-probability bias (D3). Their estimands and tests are
defined in Methods (Problem formulation and Statistical Analyses).

\subsection*{D1: Method rankings agree within the matched physical panel}
\begin{figure}[htbp]
  \centering
  \includegraphics[width=\linewidth]{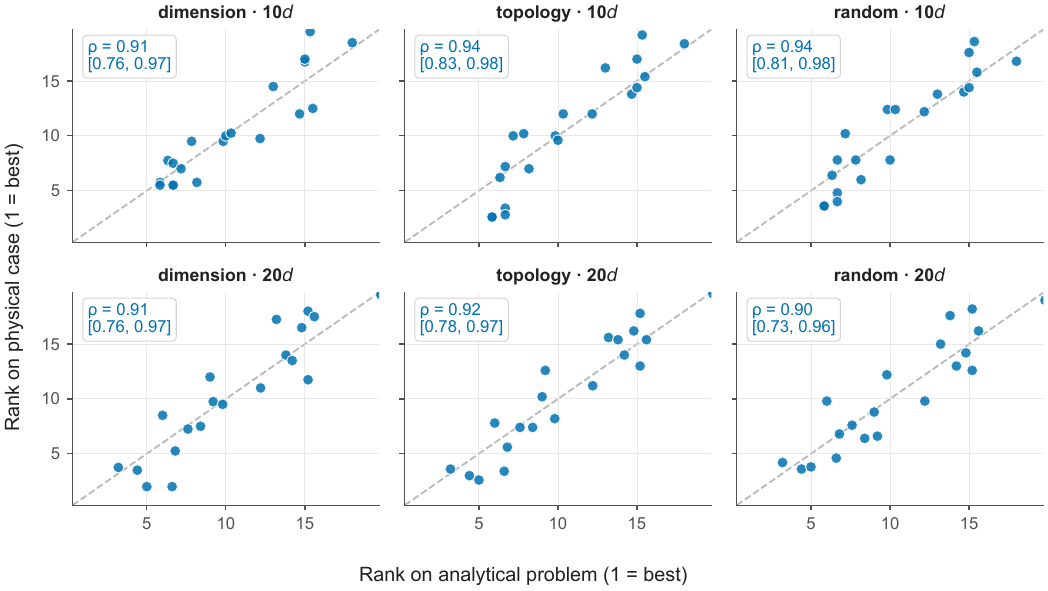}
  \refstepcounter{figure}\par\smallskip
  {\small Figure~\thefigure}
  \label{fig:d1}
\end{figure}

Method rankings agree between the analytical test problems and the matched
physics-grounded panel. Under the primary rank comparison at $10d$, which scores
successful runs, the Spearman rank correlation between the two method orderings
is $\rho=\NumDOneRho{}$ with 95\% confidence interval
[\NumDOneCILo{}, \NumDOneCIHi{}] (Fig.~\ref{fig:d1}). The Spearman
interval lies entirely above the prespecified low-correlation threshold of
$\rho=0.70$, indicating rank transfer within the matched panel.
The registered Kendall sensitivity statistic agrees with the Spearman result
in direction and ordering: $\tau=\NumDOneKendallTau{}$ with 95\% confidence
interval [\NumDOneKendallTauCILo{}, \NumDOneKendallTauCIHi{}].
Its confidence interval provides a separate robustness summary. The panel-level
criterion allows nearby methods to exchange individual ranks; the full
pairing--budget table of both statistics is in Supplementary Table~S13.

The two panels also identify a similar group of leading methods. In each of
the six pairing--budget comparisons, the top three methods are drawn from
the same group: space-filling designs paired with Gaussian-process
surrogates~\cite{sacks1989,rasmussen2006,jones1998} and maximum-variance active
learning. At most two of the three method names differ between panels, and
no method moves more than $4.6$ rank positions (mean absolute shift
$1.4$--$1.7$ positions). These aggregate rankings support shortlisting
candidate methods within the matched panel. That panel spans $3$--$10$
input dimensions, reflecting the range of the analytical anchors; the
$16$- and $20$-dimensional physical cases do not enter this comparison.

Rank agreement persists across the three prespecified pairing definitions
(dimension-matched, topology-matched and random-matched) at both $10d$ and
$20d$. Across these six comparisons, Spearman $\rho$ ranges from $0.90$ to
$0.94$, and every $95\%$ bootstrap interval obtained by resampling methods
lies above $0.70$, with a lowest lower bound of $0.73$ (Supplementary
Table~S13). Assigning failed cells
the registered denominator penalty changes $\rho$ by at most $0.044$.
Exploratory removal of each analytical anchor in turn also leaves the
correlation above the threshold, with a minimum of $0.838$ across all
pairing--budget combinations (Supplementary Table~S10).

Uncertainty is wider when assessed across cases rather than methods. The
complete-case policy retains four of the six physical cases for the
dimension-matched pairing and five for each of the other pairings at both
budgets. For the primary dimension-matched comparison, independently
resampling the six analytical functions and four complete physical cases
($10^{4}$ draws) gives a $95\%$ interval of
$\NumDOneCaseAxisCILo$--$\NumDOneCaseAxisCIHi$. The fraction of resamples with
$\rho<0.70$ is \NumDOneCaseAxisProbBelow{}. This exploratory check limits
confidence in extending the observed agreement to other collections of
cases. Split-half reliability diagnostics for these small panels are
reported in the Supplementary Information.

\subsection*{D2: The $10d$ rule varies across response-feature groups}
\begin{figure}[htbp]
  \centering
  \includegraphics[width=\linewidth]{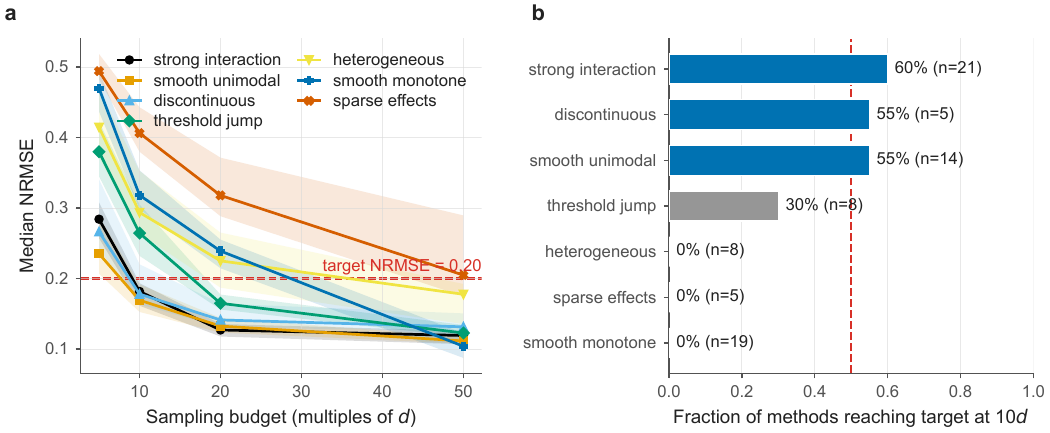}
  \refstepcounter{figure}\par\smallskip
  {\small Figure~\thefigure}
  \label{fig:d2}
\end{figure}

At the registered accuracy target $\varepsilon=0.20$, $3$ of the $7$
response-feature groups pass the $10d$ rule~\cite{loeppky2009} by point
estimate (\NumDTwoFracPassMain{} of groups; Fig.~\ref{fig:d2}). Accuracy is
measured by normalised root-mean-square error (NRMSE), averaged over the
three outputs. A group passes when at least half of the full
\NumNMethods{}-method pool reaches the target by $10d$. Error summaries
use successful runs, while all methods remain in the pass-rate denominator
(Methods; Supplementary Table~S5). A majority of methods pass for the
smooth-unimodal, discontinuous and strong-interaction groups (55--60\%).
None passes for the smooth-monotone, heterogeneous or sparse-effects
groups at this budget.

Larger budgets help some combinations, but do not ensure that every method
reaches the target. Among methods that reach it at a tested budget, the
median required budget is $20d$ for the heterogeneous group and $50d$ for
the smooth-monotone and sparse-effects groups. Across individual
groups, $5$--$10$ of the \NumNMethods{} methods never reach the target
within the tested range, which ends at $50d$. These groups include
higher-dimensional cases such as the twenty-segment variable-section beam
and the sixteen-input multilayer thermal wall, so the feature-group summaries
combine differences in dimension and response structure. These results
support treating $10d$ as a checkpoint for method- and response-specific
budget assessment, not a general accuracy guarantee.
Supplementary Figure~S1 shows method ranks within each response-feature group
at the largest tested budget. Supplementary Figure~S2 reports observed
accuracy--time comparisons across budgets under successful-run and
failure-inclusive summaries.

Budget adequacy also depends on the required accuracy across outputs. In an
exploratory check using the worst-output NRMSE in place of the three-output
mean, $\NumDTwoAltMetricPass$ of the $\NumDTwoAltMetricNClasses$ groups pass
at $10d$, with the data, threshold and denominator policy unchanged
(Supplementary Information). An average across outputs can therefore mask
the accuracy requirements of the most difficult response. This check
complements the registered mean-output criterion and motivates examining
each important output when choosing a budget.

The registered seven-group test is inconclusive: the nominal one-sided
Clopper--Pearson upper bound is $\NumDTwoCPUpper{}$, above the prespecified
$4/7$ cutoff. Cases can carry more than one response-feature label, so the group
outcomes overlap and the binomial coverage is approximate. The decision
rule and its implications for a seven-group panel are given in Methods.

\subsection*{D3: Plug-in failure-probability estimates have a positive average bias}
Plug-in failure-probability estimates show positive mean signed bias across
the evaluated runs. Across \NumDThreeNRuns{} reliability runs at $10d$, the
pooled mean signed bias is \NumDThreePooledBias{}, or approximately $2.64$
percentage points. Each run contributes the signed bias of the thresholded
output with the largest absolute probability error. Resampling whole
physical cases gives a 95\% confidence interval of
[\NumDThreePooledCILo{}, \NumDThreePooledCIHi{}] for the pooled mean.

The magnitude and uncertainty of this effect depend on case composition.
The most influential case contributes \NumDThreeTopCaseSharePct{}\% of
the pooled mean. Removing it leaves a positive point estimate, but the
case-cluster interval becomes
[\NumDThreeLooCaseCILo{}, \NumDThreeLooCaseCIHi{}] and includes zero.
Further case-level checks, leave-one-case-out estimates and
bias-corrected and accelerated (BCa) bootstrap intervals are reported in
Supplementary Tables~S8 and~S11.

An exploratory output-aggregation check averages signed
bias across thresholded outputs within each run, giving a pooled mean of
$0.0193$ with a case-cluster bootstrap 95\% interval of $[0.0008, 0.0396]$
under the same resampling scheme.

The registered one-sided Wilcoxon tests target the distributional location
of per-cell signed bias, whereas the bootstrap interval estimates
uncertainty in the pooled mean. Under the per-cell analysis,
\NumDThreeNSigMethods{} of \NumDThreeNTested{} methods show positive-location
bias after Holm correction. These tests summarise repeated runs within the
\NumDThreeNCases{} physical cases, not independent case-level replications.
With cases treated as the independent units, \NumDThreeNCaseHolmSurvivors{}
of \NumDThreeNTested{} methods survive Holm correction, and
\NumDThreeNClusterExclZero{} method-level case-cluster intervals exclude
zero. The positive pooled mean therefore motivates case-specific
calibration checks before a surrogate probability is used in a decision.
Method rankings and probability errors address distinct aspects of
performance.

\begin{figure}[htbp]
  \centering
  \includegraphics[width=\linewidth]{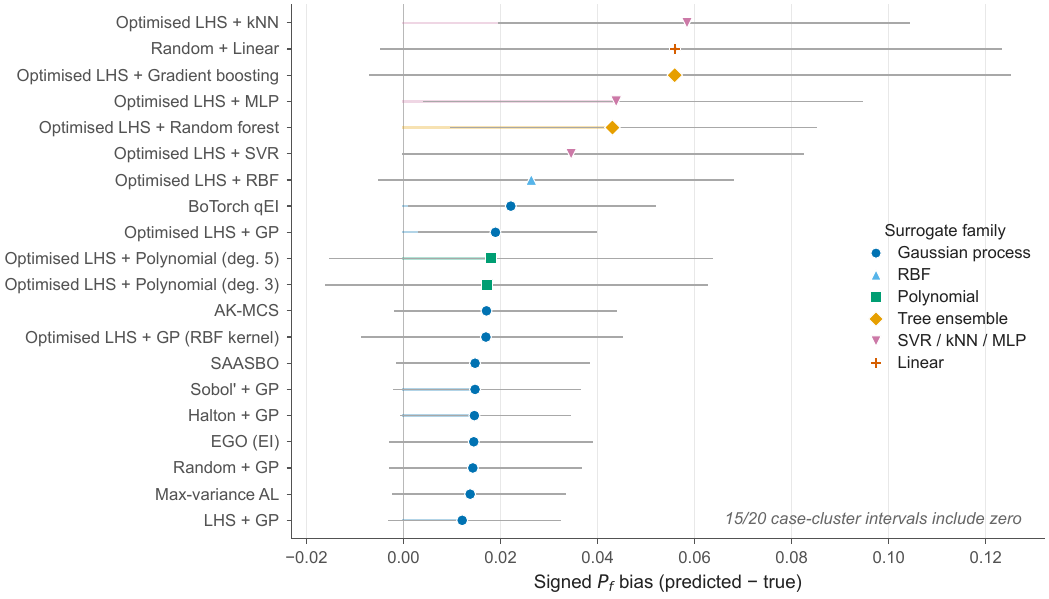}
  \refstepcounter{figure}\par\smallskip
  {\small Figure~\thefigure}
  \label{fig:d3}
\end{figure}

Mean signed bias also varies across the implemented method combinations
(Fig.~\ref{fig:d3}; Supplementary Table~S6). The static designs paired with
Gaussian-process (GP) surrogates have mean biases of $0.012$--$0.019$,
whereas BoTorch qEI has a mean bias of $0.0221$. The largest values,
$0.056$--$0.058$, occur for optimised Latin-hypercube sampling (LHS) paired
with gradient-boosted trees or $k$-nearest neighbours, and random sampling
paired with a linear model. Mean bias is positive in all six registered
method groups, which distinguish static designs and different sequential
strategies. Figure~\ref{fig:d3} instead groups methods by surrogate family.
Because acquisition strategies and
surrogate choices are not fully crossed, the comparison describes the
implemented combinations rather than their separate
effects~\cite{echard2011,bichon2008,teixeira2021,moustapha2022}.
With limited training data, surrogate models may smooth the failure
boundary and shift the predicted failure region.

Held-out classification assesses how well the surrogate identifies failure
points. Balanced accuracy averages sensitivity and specificity. The
reported summary takes its maximum across thresholded outputs within each
run, giving an optimistic, best-output view that differs from the output
selection used for signed bias. Mean balanced accuracy is approximately
$0.85$ for the leading methods and $0.70$--$0.77$ for methods such as
gradient-boosted trees and $k$-nearest neighbours (Supplementary Table~S6).
These scores describe classification performance; probability calibration
is assessed separately through the failure-probability error.

\section*{Discussion}
\noindent\textbf{Principal findings.}
The study separates ranking agreement from sample-budget adequacy and
failure-probability calibration in low-order engineering simulators. Method
rankings transferred within the matched physical-case panel. At $10d$, three
of seven response-feature groups met the adequacy criterion by point estimate;
the prespecified test was inconclusive. Probability-of-failure estimates
showed positive average bias. These findings describe the registered
panel and its response structures.

\noindent\textbf{Interpreting the transfer boundary.}
Relative rankings can remain similar when changes in prediction error affect
several methods in the same direction. In the matched panels, D1 shows
agreement in relative performance. D2 and D3 evaluate complementary aspects of
performance on the physical cases: meeting an accuracy target and estimating
failure probabilities. Together, these analyses motivate assessing prediction
accuracy and probability error separately when selecting a method. A matched
comparison of budget requirements and probability errors would directly test
their transfer from analytical to physical cases.

Loeppky et al.~\cite{loeppky2009} provided evidence for the $10d$ guideline
for initial designs in Gaussian-process emulation, relating prediction
accuracy to overall sensitivity and effect sparsity. Here, adequacy means
that at least half of
\NumNMethods{} fixed sampling--surrogate combinations meet a specified
prediction-error target. In an exploratory reanalysis, switching from
mean-output to worst-output error reduces the number of passing
response-feature groups from three to zero. This highlights the importance of
specifying output-level accuracy requirements when applying dimension-based
budget guidance.

\noindent\textbf{Practical design--model choices.}
For an initial surrogate when little is known about the response, a
space-filling design paired with a Gaussian process is a useful starting
family: these fixed combinations lead the overall physical-case rankings at
both $10d$ and $20d$. An exploratory stratification of the frozen sweep adds
more specific starting choices (Supplementary Table~S14). Where preliminary
physics or screening suggests strong input interactions, an optimised Latin
hypercube paired with a Gaussian process has the best mean within-case rank
among the 20 tested combinations at both budgets across the 21 cases carrying
that response-feature label. Where only a few inputs appear influential, Sobol' points
with a Gaussian process lead the five sparse-effects cases at $10d$; at $20d$,
Halton points with a Gaussian process lead that small group. These fixed
design--model combinations provide candidates for a case-specific pilot, with
sampling design and surrogate assessed jointly. Use the pilot to compare
error on each important output and to adjust the sample budget: $10d$ is a checkpoint, while
heterogeneous or sparse-effect responses may warrant testing $20d$--$50d$.
For thresholded outputs, check probability calibration separately before
safety use; balanced classification accuracy does not establish reliable
failure probabilities.

\noindent\textbf{Scope of inference.}
The benchmark is deliberately a controlled panel of deterministic, single-fidelity
simulators. It is designed to expose response-structure effects before methods
are deployed on higher-fidelity or stochastic engineering models. Quantitative
estimates refer to the \NumNCases{} cases, the six domains and the registered
budgets; D1 uses the prespecified matched panel, and D3 uses the 16 cases with
explicit failure boundaries. The per-output analysis (Supplementary Table~S12)
and the worst-output sensitivity check in D2 keep differences in output
difficulty visible alongside the three-output mean. D2 is
reported as a point-estimate pattern with an explicitly inconclusive seven-group
test, while D3 is reported as an aggregate calibration tendency for the tested
failure-probability range. These design boundaries identify the physical cases
and response structures that should be checked when the benchmark is extended.

\noindent\textbf{Maintenance and extension.}
DOE-Benchmark is a community resource that combines physics-grounded cases,
failure-aware metrics and prespecified analyses~\cite{nosek2018prereg,pineau2021}.
Its structure keeps extensions auditable. Future iterations can add higher-dimensional
and multi-physics cases, register additional acquisition functions and extend
the probability-of-failure analysis across budgets. A dedicated comparison of
discrepancy-optimised uniform design~\cite{fang2000uniform} with Sobol' and
Halton sampling is also reserved for future work. Each extension should
specify its construction and evaluation protocol before generating new results.

\subsection*{Conclusions and implications for practice}
DOE-Benchmark connects three practical decisions to evidence from a shared
library of low-order engineering simulators. D1 supports using analytical
rankings to shortlist methods within the evaluated panel. D2 shows why that
shortlist still needs application-specific budget checks, and D3 shows why
failure-probability calibration requires a separate assessment. Together,
these findings support a workflow that selects candidate design--model
combinations, checks learning curves and validates thresholded outputs before
deployment. The benchmark supplies reusable cases and analysis records for
testing this workflow and extending the comparison to additional designs and
higher-fidelity models.

\section*{Methods}
\subsection*{Problem formulation}
Each benchmark case $c$ is a deterministic simulator
$f_c:\mathcal{X}_c\subset\mathbb{R}^{d_c}\to\mathbb{R}^{3}$ on a bounded input
domain of dimension $d_c\in[3,20]$, returning three physical outputs per
design. Failure events are defined separately for each output carrying a threshold
in the case metadata. For such output $j$, let $y_{c,j}(x)$ indicate whether
$f_{c,j}(x)$ crosses that threshold in the specified direction.
The reference failure probability is
$P_{f,c,j}=\mathbb{E}_{x\sim\pi_c}[y_{c,j}(x)]$ under the fixed input
distribution $\pi_c$. Its numerical estimate is the fraction of held-out
points crossing the threshold; the surrogate uses the same points and threshold.
These output-threshold events are distinct from solver exceptions or infeasible
training evaluations.  A \emph{method} is a pair (space-filling or sequential sampler,
surrogate model) that, given a budget of $n=m\,d_c$ evaluations, returns a fitted
surrogate $\widehat{f}_c$ and, on failure-boundary cases, a plug-in estimate
$\widehat{P}_{f,c}$.  Methods are evaluated at budget multipliers
$m\in\{5,10,20,50\}$ over $R=\NumNRepeats{}$ seeded repeats, and predictive
accuracy is scored by the normalised root-mean-square error (NRMSE) of
$\widehat{f}_c$ on a held-out Sobol' test set~\cite{sobol1967}. NRMSE is the root-mean-square error (RMSE) for each output divided by its
test-set sample standard deviation ($N_{\mathrm{test}}-1$ denominator),
averaged over the three outputs, where $N_{\mathrm{test}}$ is the test-set size.
Each completed run therefore contributes one scale-free score. A per-output breakdown of this
average is reported in Supplementary Table~S12 so that heterogeneity between
outputs remains visible. All methods use the same held-out test points, seed schedule, budget
multipliers and failure classification; no method receives method-specific
tuning or additional evaluations. The three research questions are
formalised by the following estimands:
\begin{itemize}
  \item \textbf{D1: Rank transfer.} With $r^{\mathrm{ana}}$ and
  $r^{\mathrm{phys}}$ the method-rank vectors on analytical test problems
  and on the physics-grounded cases at a common budget, the estimand is the
  Spearman rank correlation
  $\rho=\operatorname{corr}_{\mathrm{S}}(r^{\mathrm{ana}},r^{\mathrm{phys}})$.
  The analytical side comprises six classical test functions spanning
  $d=2$--$10$: Branin ($d=2$), Ishigami ($d=3$), Friedman ($d=5$), Hartmann ($d=6$), the
Sobol' $g$-function ($d=8$) and the wing-weight function ($d=10$). These
functions serve only this transfer analysis and are not part of the benchmark
proper.  The registered rank-reversal threshold is $\rho<0.70$.
  The primary rank estimator filters rows with a non-success status and then drops a case if any
  method is missing at that budget (complete-case ranking).  Consequently, the
  six nominal physical cases contribute 4--5 complete cases per pairing and
  budget; these effective counts are recorded in the D1 correlation artefact.
  \item \textbf{D2: Budget adequacy.} For each method $a$, response-feature group $t$ and
  budget multiplier $m$, let $E_{a,t}(m)$ be the median NRMSE over successful
  runs pooled across cases carrying that response-feature label. The first observed
  multiplier reaching the target is
  $m^\star_{a,t}=\min\{m\in\{5,10,20,50\}:E_{a,t}(m)\le\varepsilon\}$,
  with $\varepsilon=0.20$. No interpolation or monotone smoothing is used.
  If no tested multiplier reaches the target, the method is recorded as
  never passing within the swept range. A response-feature group \emph{passes} at
  $10d$ if at least half of all \NumNMethods{} methods have
  $m^\star_{a,t}\le10$; the discovery estimand is the number of passing
  groups out of seven. Reported median required multipliers include only
  methods reaching the target at some tested budget; never-passing counts
  are reported separately.
  \item \textbf{D3: Failure-probability bias.} For each failure-boundary case the
  output-specific signed bias is $\Delta_j=\widehat{P}_{f,j}-P_{f,j}$, with $P_{f,j}$ evaluated here as the empirical held-out reference.
  Each completed run contributes $\Delta_{j^\star}$, where
  $j^\star=\arg\max_j|\Delta_j|$ over outputs with thresholds; ties use the
  first output in archive order. The reported mean pools this selected signed
  bias at $10d$, retaining the sign of the largest absolute error. It is not
  the bias of a joint system-failure probability. Positive values denote
  over-estimation for the selected output.
\end{itemize}

\subsection*{Design criteria}
The benchmark follows six criteria, each mapped to a concrete construction
decision. (1)~\emph{Traceable ground truth}: every case is a
deterministic physical simulator with a source fingerprint and a documented
reconciliation of formula and code (case library).  (2)~\emph{Explicit failure
boundaries}: a subset of cases carries feasibility maps so that
probability-of-failure estimates can be scored against a reference, which is what
makes D3 measurable (case library).  (3)~\emph{Response-feature coverage}: cases carry
seven response-feature labels so that the $10d$ analysis can be stratified
(case library). (4)~\emph{Representative method pool}: the pool ranges across
samplers, surrogate families and sequential strategies to support the D1 ranking
(method pool). (5)~\emph{Prespecification}:
hypotheses, thresholds and the multiple-testing policy are frozen before the
sweep (statistical analysis).  (6)~\emph{Scripted reproducibility}: every figure,
number and table regenerates deterministically from the archive
(reproducibility). Deterministic physical simulators provide repeatable failure labels from
which D3 estimates reference $P_f$ on a finite test set; emulator resources such as Olympus~\cite{hase2021olympus}
carry model error and are outside this endpoint.

\subsection*{Simulation case library}
Cases are registered through the benchmark's case registry and audited
against code-level metadata, implementation notes and available external sources.
For each case, the audit records the physical scope, formula/code status,
targeted physics tests where applicable and cross-validation coverage.  The library spans six domains and 3--20 input dimensions, with
three outputs per case, and sixteen of \NumNCases{} cases carry explicit failure
boundaries. Twenty-three cases are interaction-dominated for their selected audit output.
The seven potentially overlapping response-feature labels (smooth unimodal, smooth monotone,
discontinuous, threshold jump, strong interaction, heterogeneous and sparse
effects) are recorded in the case metadata and reported alongside Sobol'
sensitivity summaries in the case registry and accompanying datasheet; Supplementary
Tables~S2 and~S3 summarise sensitivity and case-validation metadata.  All cases are simplified
closed-form or low-order numerical physics models, including a 15-station
blade-element-momentum hover model, a modified-Newtonian waverider and
lumped-parameter thermal models. Here `physics-grounded' denotes documented
physical provenance and conservation structure at low fidelity. The conclusions
therefore describe this class of low-order simulators; extension to high-fidelity
  simulation remains a question for future benchmark iterations. The generated
  case-validation summary reports evidence tiers, separating
  plausibility-only cases from cases backed by external validation notes,
  references or analytic controls. Plausibility-only cases act as benchmark
  stress tests and the benchmark makes no strong external case-level validation
  claims for them; these records are distributed with the benchmark archive.
Each case also has an adjacent evidence note that distinguishes source-supported
equations from adapted coefficients, selected parameter ranges and regression
tests. These notes disclose inactive inputs, unreachable failure predicates
within the declared domain, backend fallbacks and discrepancies between legacy
comments and executable code. A cited physical model or a passing software test
does not establish experimental validation of the implemented case.

\subsection*{Method pool}
The pool combines five space-filling samplers: random sampling,
Latin-hypercube sampling~\cite{mckay1979}, maximin-optimised Latin
hypercubes~\cite{morris1995}, and the low-discrepancy Sobol'~\cite{sobol1967} and
Halton~\cite{halton1960} sequences. These are paired with surrogate models
spanning Gaussian-process (GP)/kriging regression~\cite{sacks1989,rasmussen2006},
radial-basis-function~\cite{hardy1971}, polynomial,
support-vector~\cite{smola2004}, random-forest~\cite{breiman2001},
gradient-boosted-tree~\cite{friedman2001}, $k$-nearest-neighbour,
multilayer-perceptron~\cite{rumelhart1986} and linear-regression learners.  Sequential strategies include
efficient global optimisation (EGO)~\cite{jones1998}, Bayesian optimisation with
expected improvement and its high-dimensional sparse axis-aligned subspace (SAAS)
variant~\cite{shahriari2016,snoek2012,balandat2020,eriksson2021},
active-learning maximum-variance sampling~\cite{mackay1992} and the
active-Kriging Monte Carlo Simulation (AK-MCS) reliability sampler~\cite{echard2011}.
The registered inclusion criteria were established use in engineering
design-of-experiments practice, a maintained reference implementation and
tractable runtime at the scale of the full \NumTotalCells{}-cell grid. Deep-kernel
Gaussian-process and neural-operator baselines will be considered in future
iterations. All
\NumNMethods{} methods and their hyperparameters are fixed in the
preregistration and listed in Supplementary Table~S1. Uniform design is outside the present method pool and is reserved for a future comparison.
  Every method is
evaluated on the same case-specific held-out Sobol' test set, with identical
budget accounting, paired (case, repeat) seeds and no researcher tuning after
inspecting production outcomes. For BoTorch qEI and SAAS, a failed
\texttt{SingleTaskGP} fit is retried once with a newly instantiated model
under the same configuration.

Sequential methods are scored as global surrogates. The adaptive phase
collects a design; the reported accuracy then comes from refitting the
method's prediction model on that design and predicting the same held-out
Sobol' test set used for the static methods. For EGO, maximum-variance
sampling and AK-MCS the acquisition and final models belong to the same
Gaussian-process family, so the convention is close to a like-for-like
evaluation. The AK-MCS comparator uses the first output and a fixed zero
acquisition threshold in that output's original units, distinct from the
case-specific thresholds used for D3 scoring (Supplementary Information,
Method pool and hyperparameters). The SAAS comparator combines
budget-limited SAAS-guided sampling
with a final maximum-likelihood \texttt{SingleTaskGP} refit. Its reported
performance corresponds to the archived NUTS settings of four warm-up steps,
four sampling steps and thinning of one (Supplementary Table~S1).

\subsection*{Benchmark protocol}
The registered production sweep uses \NumNMethods{} methods, budgets
\NumBudgetList{}, \NumNRepeats{} repeats, \NumMCNoiseNTest{} Sobol' test
points~\cite{sobol1967,saltelli2008} and seed start \NumSeedStart{}.  The intended full grid contains
\NumTotalCells{} cells.  Repeats share paired seeds keyed by (case, repeat) from
\NumSeedStart{} to align stochastic inputs across methods.
All \NumNRepeats{} repeats of a case share the same held-out Sobol' test set
and its associated uncertainty. The D3 bootstrap resamples whole cases,
retaining all within-case observations together to preserve their dependence
structure. D1 instead
resamples the finite method panel. D2 reports a nominal binomial bound on
the seven overlapping response-feature group outcomes.  The archive records the raw sweep results
together with the command history and case/method source fingerprints needed
to regenerate every number in this paper.  Finite-test-set sensitivity is reported from a separate optimised-LHS--GP diagnostic at $20d$ using \NumMCNoiseNTest{} test points across \NumMCNoiseNCases{} cases, with median relative CI width
\NumMCNoiseMedianRelWidthPct{} percent and maximum relative CI width
\NumMCNoiseMaxRelWidthPct{} percent (Supplementary Table~S9).

\subsection*{Statistical Analyses}
The hypotheses, thresholds and multiple-testing policy were frozen before the
full sweep, together with explicit falsification clauses;
the protocol is recorded in the preregistration and statistical analysis
plan~\cite{nosek2018prereg}. The freeze date is an author attestation rather than a third-party timestamp.
The code repository history was created after the sweep, so the frozen protocol
is evidenced by the archived preregistration document, its amendment log and the
archived source fingerprints, not by version-control timestamps. Formally, D1 registers the rank-reversal hypothesis
$H_1^{\mathrm{D1}}:\rho<0.70$ and treats a bootstrap confidence interval lying
entirely above $0.70$ as falsifying it (i.e.\ as evidence of transfer); D2 tests
whether the observed number of passing response-feature groups is compatible with
adequacy using a one-sided binomial (Clopper--Pearson) bound, interpreted as
nominal because response-feature groups can overlap; and D3
tests $H_0^{\mathrm{D3}}:\operatorname{median}(\Delta)=0$ against
$\operatorname{median}(\Delta)>0$ per method, with Holm control across the
discovery family. The signed-rank location interpretation requires symmetry;
with within-case dependence, per-cell $p$-values remain protocol summaries
and do not provide independent case-level confirmation.
  D1 reports rank-transfer correlations with bootstrap confidence
  intervals~\cite{efron1979}. The D1 bootstrap resamples the finite $N=20$
  method panel, so its interval quantifies uncertainty for that panel.
D1 Spearman $\rho$ is interpreted as the rank-transfer effect-size estimator,
with its bootstrap interval reporting precision.  D2 reports the fraction of
response-feature groups for which the $10d$ rule meets the registered error
  threshold with a nominal one-sided Clopper--Pearson upper confidence bound
  ~\cite{clopper1934} on the pass count. Because the registered decision
  requires that one-sided upper bound to fall below $4/7$, the test can reject
  only when at most one of the seven groups passes; the observed count of three
  therefore leaves the decision indeterminate rather than supporting the null.
  Cases may carry more than one response-feature label, so the seven
  group-level outcomes are not independent and the nominal coverage of the
  Clopper--Pearson bound is approximate under this overlap. D3 reports
probability-of-failure signed bias from one-sided Wilcoxon signed-rank
tests~\cite{wilcoxon1945} and method-level Holm-adjusted inference across the
  \NumDThreeNTested{} D3 methods~\cite{holm1979}. No method fell below the
  registered minimum of ten runs per method, so no method was excluded for low
  effective run count (\NumDThreeNLowN{} exclusions). These tests
  operate on per-cell values, with dependence among cells sharing a physical
  case. The primary uncertainty estimator is the case-cluster bootstrap; an
  i.i.d. bootstrap is retained as a sensitivity table so the cluster-vs-i.i.d.
  CI-width ratio is visible (the cluster interval is $3.3$--$5.6\times$ wider;
  see Supplementary Table~S7).  The family-wise error rate is \NumHolmFWER{}
  across a single Holm--Bonferroni family of \NumHolmFamilySize{} registered
  hypotheses, with step-down thresholds \NumHolmThresholds{}.
Bonferroni and Benjamini--Hochberg false-discovery-rate control~\cite{benjamini1995}
are retained only as sensitivity summaries in the Supplementary Information and
do not replace the prespecified Holm decision rule.
Post-hoc robustness analyses supplement the
registered estimators without altering them.  For D1, a leave-one-function-out
analysis removes each of the six analytical anchors in turn and recomputes
Spearman $\rho$ for every pairing--budget combination (Supplementary
Table~S10). A rank-policy sensitivity recomputes $\rho$ under the
penalised-failure policy instead of the registered complete-case policy, and
changes $\rho$ by no more than $0.044$ in any pairing--budget combination.  For D3, the pooled signed bias is recomputed with a BCa case-cluster bootstrap ($B=10^4$;
jackknife-over-cases acceleration) and with each of the $16$ failure-boundary
cases left out in turn (Supplementary Table~S11).  These analyses, like all
exploratory strata, are outside the Holm-corrected discovery family.
Additional exploratory checks assess case-axis variability in D1 and
worst-output scoring in D2. The per-output analyses are also exploratory.
For practitioner guidance, we also compare the
fixed design--model combinations using mean within-case ranks of successful-run
median NRMSE, stratified by the case metadata (Supplementary Table~S14).

\subsection*{Reproducibility}
During manuscript and software-documentation preparation, generative
artificial-intelligence (AI) tools were used for language editing, code
inspection and test orchestration.  Their use included manuscript consistency checks, reference-metadata
verification and assistance with analysis-script development and review. Simulation results
originate from the archived computational runs. The authors are responsible
for verifying the scientific decisions, numerical outputs and final claims.

The supplied analysis scripts generate numerical summaries, figures and
tables from the archived results and documented case, method and protocol
settings. The startup record documents Python and core scientific-package
versions, linear-algebra thread settings and the random-seed policy.
A dependency listing captured during post-run packaging supplements these
records but does not fully specify the original execution environment.
Computational conditions and limitations on re-execution are described in
the Supplementary Information (Computational environment and run conditions).

\section*{Data availability}
The DOE-Benchmark repository contains the raw simulation outputs, derived
analyses and source data for Figs.~1--4, Supplementary Figures~S1--S2 and
Supplementary Tables~S1--S15, together with the preregistration, amendment log
and statistical analysis plan. The repository is available at
\url{https://github.com/wangbinglin14-nudt/DOE-Benchmark}.

\section*{Code availability}
The same repository
(\url{https://github.com/wangbinglin14-nudt/DOE-Benchmark})
contains the simulation case library, registered methods,
analysis and plotting scripts, tests, per-case evidence notes and reuse
documentation. The scripts regenerate the numerical summaries, figures and
tables from the archived results and documented metadata. The formal startup
record is included; exact re-execution of the raw sweep additionally requires
reconstruction of the formal run environment.

\bibliographystyle{naturemag}

\section*{Acknowledgements}
We thank the researchers who supported the DOE-Benchmark project. We also
acknowledge the computational resources provided by the National University
of Defense Technology.

\section*{Funding}
This work was supported by the NSAF (No.\ U2230208), the National Natural
Science Foundation of China (Grant Nos.\ 12371259 and 12671309), the Young Scientists
Fund of the National Natural Science Foundation of China (Grant No.\ 12401327),
the Fundamental Research Funds for the Central Universities (No.\ 63263100), and
the Youth Foundation of the National University of Defense Technology
(Grant No.\ ZK25-10).

\section*{Author contributions}
B.W. conceived the study. B.W. and S.C. designed the benchmark.
B.W., S.C. and J.Z. revised the code. J.Z. and X.D. led the computational
experiments. B.W., S.C., J.Z. and X.D. contributed to writing and revising
the manuscript. Y.Z., F.S., Z.L. and J.S. provided guidance on figure
preparation and manuscript revision. All authors contributed domain-specific
expertise and experimental work.

\section*{Competing interests}
The authors declare no competing interests.

\section*{Supplementary Information}
The Supplementary Information contains Tables~S1--S15
and Figures~S1--S2. It documents the method pool, case library, statistical
policies, sensitivity analyses, exploratory design--model guidance,
computational environment and run conditions. Table~S15 describes all 34 cases.
Numerical tables derive from the
archived results; descriptive tables use documented method, case and protocol
metadata.

\clearpage
\section*{Figure legends}

\noindent\textbf{Figure 1.} \textbf{Scope of DOE-Benchmark.} \textbf{a},~The \NumNCases{}
  physics-grounded cases span six engineering domains and input dimensions
  from 3 to 20; columns show distinct dimensions at equal spacing. Circle area and the number printed inside a circle give the
  number of cases at a domain--dimension combination; unlabelled circles denote
  one case.  \textbf{b},~The \NumNMethods{} evaluated methods comprise 15
  static sampling--surrogate combinations and five sequential strategies.\par

\noindent\textbf{Figure 2.} \textbf{D1 rank transfer.} Method rank on the analytical test
  problems (horizontal) against rank on the physics-grounded cases (vertical),
  scoring only successfully completed runs, for the three prespecified
  pairing definitions at the $10d$ and $20d$ budgets (one panel per
  pairing--budget combination).  Points on the diagonal have identical ranks in
  the two regimes; Spearman $\rho$ ranges from $0.90$ to $0.94$ across the six
  panels. Each point represents one method, with ranks averaged across the
  retained cases. Brackets show 95\% percentile-bootstrap confidence intervals
  for $\rho$, obtained by resampling the \NumNMethods{} methods with replacement
  ($10^{4}$ draws). The complete-case estimator retains 4--5 of the 6 nominal physical
  cases per panel; the effective counts are reported in the correlation summary.\par

\noindent\textbf{Figure 3.} \textbf{D2 sample complexity.} \textbf{a},~Median NRMSE learning
  curves by response-feature group. For each (feature group, method, budget) the median
  NRMSE and a 95\% bootstrap confidence interval of that median are computed
  over the pooled successful cells (case--method--budget--seed
  combinations) within the group; curves and shaded bands show the
  across-method median of these per-method medians and interval endpoints.
  These bands are descriptive summaries, not a 95\% confidence interval
  for the across-method curve. The headline pass counts retain all
  \NumNMethods{} methods in the denominator and summarise errors from
  successful cells; they do not assign an NRMSE penalty to failed cells.
  The dashed line marks the prespecified accuracy target
  $\varepsilon=0.20$.  \textbf{b},~Fraction of the \NumNMethods{} methods
  reaching the target by $10d$ per response-feature group (bar annotations give case counts); the
  dashed line
  marks the $50\%$ pass criterion, and grey bars fall below it.\par

\noindent\textbf{Figure 4.} \textbf{D3 calibration bias.} Signed probability-of-failure bias
  $\widehat{P}_f-P_f$ per method at the $10d$ budget, coloured by surrogate
  family with a family-specific marker shape (colour-vision-deficiency and
  greyscale safe). Every tested method has a positive point estimate;
  \NumDThreeNClusterInclZero{} of the \NumDThreeNTested{} case-cluster
  bootstrap 95\% confidence intervals include zero. No method required
  exclusion for low effective run counts at this budget.
  Per-method confidence intervals and Holm-adjusted $p$-values are given in
  Supplementary Table~S6. For legend compactness, support-vector regression,
  $k$-nearest neighbours and multilayer perceptrons share a single entry even
  though they are distinct learners; ``family'' here denotes the surrogate
  family, which is not the acquisition-policy family used in Supplementary
  Table~S6.\par

\end{document}

%% file: numbers.tex
% paper/numbers.tex — auto-generated by fill_paper_numbers.py
% Generated: 2026-09-14  Commit: 1b691bf
% DO NOT EDIT MANUALLY

\newcommand{\NumNCases}{34}

\newcommand{\NumNMethods}{20}

\newcommand{\NumNRepeats}{30}

\newcommand{\NumBudgetList}{5, 10, 20, 50}

\newcommand{\NumTotalCells}{81,600}

\newcommand{\NumSeedStart}{1000}

\newcommand{\NumHolmFWER}{0.05}

\newcommand{\NumHolmFamilySize}{3}

\newcommand{\NumHolmThresholds}{0.0167, 0.025, 0.05}

\newcommand{\NumMCNoiseNTest}{1{,}000}

\newcommand{\NumMCNoiseMedianRelWidthPct}{23.0}

\newcommand{\NumMCNoiseMaxRelWidthPct}{61.0}

\newcommand{\NumMCNoiseNCases}{4}

\newcommand{\NumDOneRho}{0.914}

\newcommand{\NumDOneCILo}{0.758}

\newcommand{\NumDOneCIHi}{0.971}

\newcommand{\NumDOneKendallTau}{0.773}

\newcommand{\NumDOneKendallTauCILo}{0.604}

\newcommand{\NumDOneKendallTauCIHi}{0.902}

\newcommand{\NumDOneCaseAxisCILo}{0.32}

\newcommand{\NumDOneCaseAxisCIHi}{0.94}

\newcommand{\NumDOneCaseAxisProbBelow}{0.33}

\newcommand{\NumDTwoFracPassMain}{43\%}

\newcommand{\NumDTwoCPUpper}{0.775}

\newcommand{\NumDTwoAltMetricPass}{0}

\newcommand{\NumDTwoAltMetricNClasses}{7}

\newcommand{\NumDThreeNSigMethods}{20}

\newcommand{\NumDThreeNTested}{20}

\newcommand{\NumDThreeNLowN}{0}

\newcommand{\NumDThreeNRuns}{9{,}570}

\newcommand{\NumDThreePooledBias}{0.0264}

\newcommand{\NumDThreePooledCILo}{0.0017}

\newcommand{\NumDThreePooledCIHi}{0.0592}

\newcommand{\NumDThreeNCases}{16}

\newcommand{\NumDThreeNClusterExclZero}{5}

\newcommand{\NumDThreeNClusterInclZero}{15}

\newcommand{\NumDThreeNCaseHolmSurvivors}{0}

\newcommand{\NumDThreeLooCaseCILo}{-0.0031}

\newcommand{\NumDThreeLooCaseCIHi}{0.0313}

\newcommand{\NumDThreeTopCaseSharePct}{51.1}

%% file: authors.tex
\author{\begin{minipage}{\dimexpr\textwidth-2\tabcolsep\relax}\centering\normalsize
\mbox{Binglin Wang\textsuperscript{1,2,*}}, \mbox{Shaoxiong Cai\textsuperscript{3}},
\mbox{Junbo Zhang\textsuperscript{1,2}}, \mbox{Xiaojun Duan\textsuperscript{4}},
\mbox{Yongdao Zhou\textsuperscript{5}}, \mbox{Fasheng Sun\textsuperscript{6}},
\mbox{Zhaohui Li\textsuperscript{7}}, \mbox{Jianguo Sun\textsuperscript{8,*}}\\[1ex]
\textsuperscript{1}National Key Laboratory of Parallel and Distributed Computing,
National University of Defense Technology, Changsha 410073, China\\[0.5ex]
\textsuperscript{2}College of Computer Science and Technology,
National University of Defense Technology, Changsha 410073, China\\[0.5ex]
\textsuperscript{3}School of Electronic Information Engineering,
Beihang University, Beijing 100191, China\\[0.5ex]
\textsuperscript{4}Department of Systems Science, College of Science,
National University of Defense Technology, Changsha 410073, China\\[0.5ex]
\textsuperscript{5}NITFID, LPMC \& KLMDASR, School of Statistics and Data Science,
Nankai University, Tianjin 300071, China\\[0.5ex]
\textsuperscript{6}Key Laboratory of Applied Statistics of the Ministry of Education and
School of Mathematics and Statistics,
Northeast Normal University, Changchun, China\\[0.5ex]
\textsuperscript{7}State Key Laboratory of Mathematical Sciences,
Academy of Mathematics and Systems Science, Chinese Academy of Sciences,
Beijing 100190, China\\[0.5ex]
\textsuperscript{8}Hangzhou Institute of Technology, Xidian University,
Hangzhou, China\\[1ex]
\textsuperscript{*}Correspondence: Binglin Wang
(\href{mailto:wangbinglin14@nudt.edu.cn}{wangbinglin14@nudt.edu.cn}) and Jianguo Sun
(\href{mailto:jgsun@xidian.edu.cn}{jgsun@xidian.edu.cn})
\end{minipage}}